\documentclass[10pt,twocolumn,letterpaper]{article}

\usepackage{wacv}
\usepackage{xurl}
\makeatletter\@namedef{ver@eso-pic.sty}{2002/11/16 v1.1b (inlined in wacv.sty)}\makeatother
\usepackage{pdfpages}

\usepackage{tcolorbox}
\tcbuselibrary{listings,breakable}
\newtcblisting{promptbox}[1]{%
  listing only, breakable,
  title={#1}, fonttitle=\sffamily\bfseries\footnotesize,
  colback=black!3, colframe=black!35, colbacktitle=black!10, coltitle=black!85,
  boxrule=0.5pt, arc=2pt, left=5pt, right=5pt, top=3pt, bottom=3pt, toptitle=2pt, bottomtitle=2pt,
  listing options={basicstyle=\ttfamily\scriptsize, columns=fullflexible, keepspaces=true,
    breaklines=true, showstringspaces=false, aboveskip=0pt, belowskip=0pt,
    literate={°}{{\textdegree}}1 {`}{{\textasciigrave}}1 {'}{{\textquotesingle}}1}}

\definecolor{wacvblue}{rgb}{0.21,0.49,0.74}
\usepackage[pagebackref,breaklinks,colorlinks,allcolors=wacvblue]{hyperref}
\usepackage{comment}
\def\wacvPaperID{*****}
\def\confName{WACV}
\def\confYear{2027}

\title{Can Multimodal LLMs Predict Rapid Intensification?\\A Leakage-Controlled Zero-Shot Benchmark for Tropical Cyclones}

\author{
Sukhada Ghewari\\
Independent Researcher, India\\
{\tt\small sukhada.ghewari@gmail.com}
\and
Harshal Tupsamudre\\
Springer Nature, India\\
{\tt\small harshal.tupsamudre@springernature.com}
}

\begin{document}
\AddToShipoutPicture*{\AtPageUpperLeft{\raisebox{-0.55in}{\makebox[\paperwidth]{\parbox{0.84\paperwidth}{\centering\scriptsize \copyright~2027 IEEE. Personal use of this material is permitted. Permission from IEEE must be obtained for all other uses, in any current or future media, including reprinting/republishing this material for advertising or promotional purposes, creating new collective works, for resale or redistribution to servers or lists, or reuse of any copyrighted component of this work in other works.}}}}}
\maketitle
\begin{abstract}
Rapid intensification (RI), defined as an increase of at least 30\,knots (kt) in the maximum sustained wind of a tropical cyclone between time \(t\) and time \(t{+}24\)\,h, remains a major challenge for intensity forecasting and can leave coastal communities with little time to prepare. In this paper, we investigate whether general-purpose multimodal large language models (LLMs) can predict RI without task-specific training and whether satellite imagery improves their predictions.

We evaluate six commercial LLMs (GPT-5 mini, GPT-5.4 mini, GPT-5.6 Luna, GPT-6 Luna, Claude Haiku~5.5, and Claude Sonnet~5.5) on a zero-shot benchmark of 2,485 six-hourly forecast cases from 140 storms during the 2016--2025 seasons. The benchmark combines data from three sources: IBTrACS best tracks, ERA5-derived environmental predictors, and GridSat-B1 infrared satellite imagery. We compare two input configurations: a sequence of past storm observations, each represented by 16 tabular features, and the same storm history augmented with storm-centered infrared images from up to the eight most recent observations. To reduce the risk of models exploiting storm identity as a shortcut, we remove storm names, dates, latitude, and longitude.

All six models achieve PR-AUCs of 0.22--0.34, approximately two to three times the chance level of 0.11. Claude Sonnet~5.5 performs best, achieving a PR-AUC of 0.344 and a Brier skill score of 0.156. Adding satellite imagery provides no clear improvement in predictive performance. However, an XGBoost model trained on storm data from 1980--2015 outperforms the best LLM, achieving a PR-AUC of 0.439 and a Brier skill score of 0.209, despite using only the 16 tabular features at the forecast time rather than the LLMs' full storm histories. These findings establish an initial benchmark for zero-shot LLM-based RI prediction and motivate further exploration of more advanced models and prompting strategies.
\end{abstract}

\section{Introduction}
\label{sec:intro}
Rapid changes in tropical cyclone (TC) intensity make it harder to forecast storm strength at landfall and the damage it may cause.
A storm is said to undergo \emph{rapid intensification} (RI) when its maximum sustained wind rises by at least 30\,kt (about 15\,m\,s$^{-1}$) in 24\,h~\cite{kaplan2003large}.
Although RI is relatively uncommon, it has significant implications for TC hazards. For example, 83\% of Atlantic major hurricanes undergo RI at some point~\cite{kaplan2003large}. 
Intensification rates in the Atlantic increased from 1982 to 2009~\cite{bhatia2019recent}, and RI shortly before landfall can leave coastal communities with little time to prepare warnings and evacuations~\cite{emanuel2017will}. Despite decades of improvement in track forecasting, intensity forecasts improved little until around 2010, and RI remains difficult to predict~\cite{bhatia2019recent, cangialosi2020recent}.

\noindent\textbf{What is a tropical cyclone?}
A TC is a rotating storm that forms over warm tropical oceans, typically where the sea surface is warmer than about 26\,$^\circ$C~\cite{gray1968global}.
TCs are classified by their maximum sustained wind into tropical depressions (below 34\,kt), tropical storms (34--63\,kt), and the strongest storms (at least 64\,kt)~\cite{nhcglossary}.
A TC with winds of at least 64\,kt is called a typhoon in the western North Pacific, a cyclone in the North Indian Ocean, and a hurricane in the Atlantic and eastern North Pacific~\cite{nhcglossary,wmotc}.
Hurricanes are classified into five Saffir--Simpson categories based on wind speed~\cite{nhc2021sshws}.

\noindent\textbf{How is RI predicted today?}
Whether and how fast a TC strengthens depends on factors such as sea surface temperature, vertical wind shear, surrounding air moisture, and distance from land~\cite{demaria1994ships,demaria2005further,kaplan2003large}.
Operational RI forecasting combines physics-based TC models with statistical approaches, including the RI index developed for the Statistical Hurricane Intensity Prediction Scheme (SHIPS)~\cite{cangialosi2020recent,demaria1994ships,kaplan2010revised}.
Recent studies have also explored neural networks that learn from satellite imagery to predict RI~\cite{griffin2022predicting,griffin2024predicting}.
Despite advances in detecting strong intensification events, official forecasts and physics-based models have not reduced their false-alarm rates~\cite{cangialosi2020recent}.

\pagebreak
\noindent\textbf{Why explore general-purpose multimodal LLMs for RI prediction?}
Recent work suggests that large language models (LLMs) can perform predictive tasks without task-specific training~\cite{brown2020language,kojima2022large}, including zero-shot time-series forecasting~\cite{gruver2023large} and classification of tabular data represented as natural-language prompts~\cite{hegselmann2023tabllm}. Meanwhile, vision-language models (VLMs) are being explored for remote-sensing image understanding~\cite{kuckreja2024geochat}. However, whether general-purpose multimodal LLMs can predict RI from storm histories, and whether satellite imagery improves their predictions, remain open questions.

Unlike models developed specifically for weather forecasting, general-purpose multimodal LLMs can take meteorological variables and satellite imagery together as input, without task-specific retraining. However, handling these inputs does not guarantee reliable forecasts. Moreover, pre-training data may contain information about historical storms, so apparent predictive skill could partly reflect memorized information rather than the ability to infer intensification from the supplied observations.

We therefore investigate three questions: \emph{(i)} can general-purpose LLMs predict RI from storm histories without task-specific training; \emph{(ii)} does adding satellite imagery improve predictive performance; and \emph{(iii)} to what extent might model performance be influenced by prior exposure to the storms being evaluated? We also compare the LLMs against a supervised XGBoost baseline to put their predictive performance in context.

\subsection{Contributions}
To our knowledge, this is the first systematic evaluation of general-purpose multimodal LLMs for zero-shot tropical cyclone RI prediction, examining the contribution of satellite imagery and comparing performance with a task-trained machine-learning baseline.

\begin{figure*}[t]
  \centering
  \includegraphics[width=\linewidth]{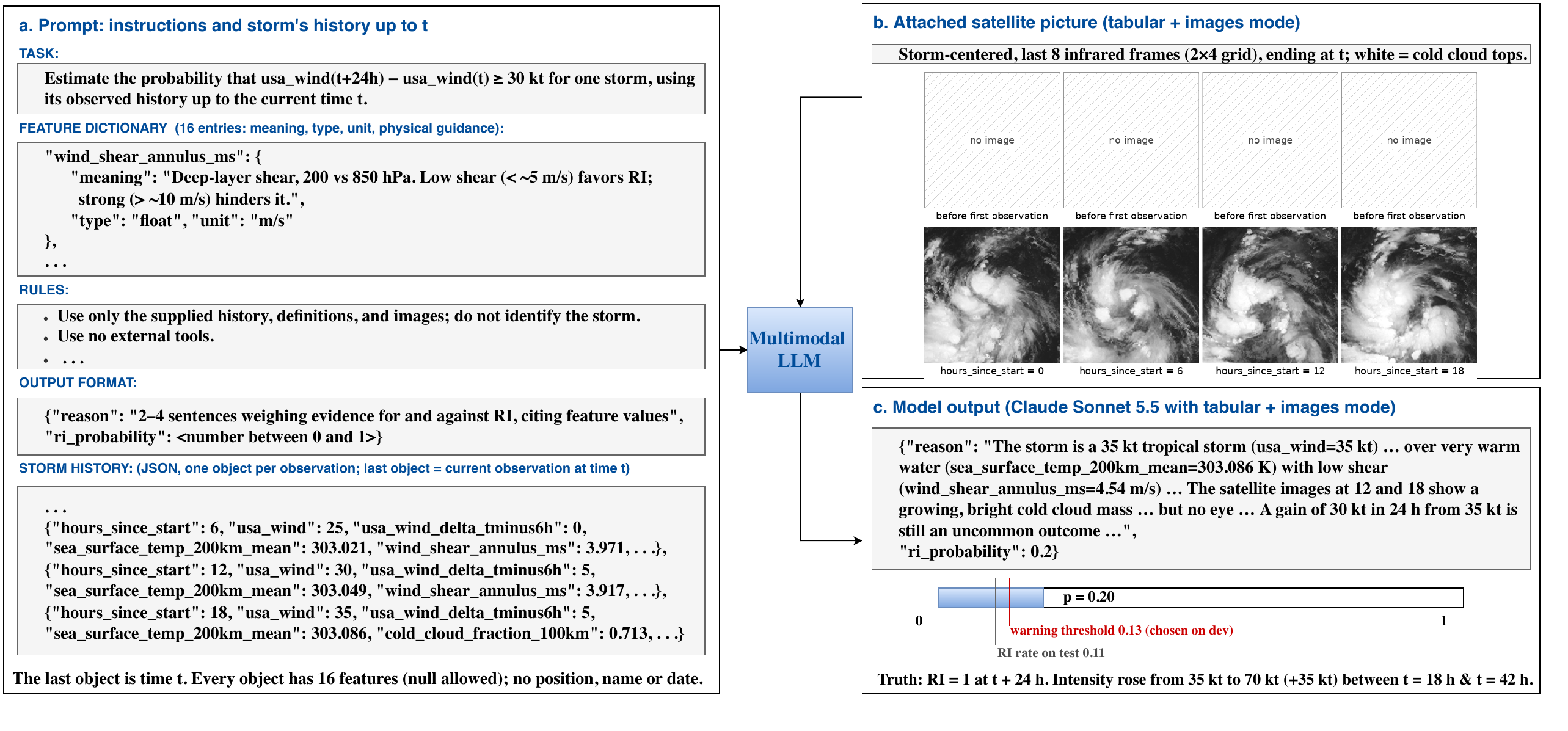}
   \caption{\textbf{One forecast case.} Typhoon Hagibis (western Pacific, 2019) at its fourth observation, 18\,h into its track. (a)~A shortened view of the prompt. It holds the storm's history as JSON up to the forecast time $t$, without position, name, or date. (b)~The picture added in the tabular + images mode, with $t$ at the bottom right. Here, Hagibis has only four observations up to $t$, so the four top boxes are marked as before the first observation. (c)~Part of Claude Sonnet~5.5's answer. Its probability of 0.20 is above its warning threshold of 0.13, so it issues a warning. The wind then rose from 35 to 70\,kt in 24\,h (\texttt{ri\_tplus24} = 1), so the warning was correct.}
  \label{fig:overview}
\end{figure*}

\noindent Our contributions are as follows:
\begin{itemize}[itemsep=1pt,topsep=2pt,leftmargin=*]

\item We develop \textbf{a zero-shot RI benchmark} (\cref{fig:overview}) combining three public data sources: IBTrACS storm tracks, ERA5 environmental data, and GridSat-B1 infrared satellite imagery. Each observation is represented by 19 derived features. The benchmark contains 2,485 six-hourly forecast observations from 140 storms. We split the data chronologically by storm season, using 2016 storms for development (40 storms, 720 observations) and 2017--2025 storms for testing (100 storms, 1,765 observations). We release the benchmark,
code, and model responses at \href{https://github.com/sukhadaghewari/tropicalcyclone-ri-bench}{github.com/sukhadaghewari/tropicalcyclone-ri-bench}.

\item We \textbf{evaluate six commercial general-purpose multimodal LLMs} from two providers: GPT-5 mini, GPT-5.4 mini, GPT-5.6 Luna, GPT-6 Luna, Claude Haiku~5.5, and Claude Sonnet~5.5. We assess their ability to identify storms from their histories and predict RI without task-specific training.

\item We \textbf{investigate potential memorization} by prompting each model to identify the storm and season from its supplied history, with and without latitude and longitude. On the development set, removing location information reduces correct identifications by GPT-6 Luna from 17 to 4 and by Claude Sonnet~5.5 from 16 to 4. On the test set, using only location-free prompts, no model correctly identifies more than 8 storms. Based on these findings, we exclude the three location-related features from RI prediction prompts, leaving 16 derived features to reduce potential information leakage.

\item We \textbf{compare LLM performance across input modalities and against a supervised baseline}. We evaluate tabular-only and tabular-plus-image inputs and compare the results with an XGBoost model trained on storm observations from 1980--2015. All six LLMs achieve PR-AUCs of 0.22--0.34, approximately two to three times the chance level of 0.11. Claude Sonnet~5.5 performs best with tabular input (PR-AUC 0.344, Brier skill score 0.156), but XGBoost performs better (PR-AUC 0.439, Brier skill score 0.209). Adding satellite imagery does not significantly improve any LLM.

\end{itemize}

The paper is organized as follows. \Cref{sec:related} reviews related work, and \cref{sec:method} describes the benchmark, models, and baseline.
\Cref{sec:results} presents the results, and \cref{sec:limitations,sec:conclusion} discuss the limitations and conclude the paper.
\section{Related work}
\label{sec:related}
In this section, we review prior work on RI prediction, zero-shot classification with LLMs, and the application of LLMs to weather forecasting.
\subsection{Predicting rapid intensification}
Kaplan and DeMaria defined RI as a wind-speed increase of at least 30\,kt in 24\,h, the 95th percentile of 24\,h intensity changes in the Atlantic~\cite{kaplan2003large}.
In the same study, they built an RI index from predictors of the SHIPS intensity model~\cite{kaplan2003large,demaria1994ships}.
Later work revised this index~\cite{kaplan2010revised} and introduced logistic regression and Bayesian models, as well as a consensus of all three~\cite{rozoff2011new,kaplan2015evaluating}.
These studies inspired our choice of predictors, including current intensity, recent intensity changes, vertical wind shear, sea surface temperature, humidity, and cold-cloud coverage.
Machine learning has added inner-core satellite observations~\cite{su2020applying} and convolutional networks that learn from infrared and microwave imagery~\cite{griffin2022predicting,griffin2024predicting}.
Satellite imagery is also used to estimate a storm's current intensity, starting with the Dvorak technique~\cite{dvorak1975} and now with convolutional networks~\cite{pradhan2018tropical,chen2019estimating}.
Global AI weather models~\cite{bi2023accurate,lam2023learning} forecast tracks well, but intensity prediction remains challenging~\cite{gomez2026tcbench}.
Unlike these purpose-built approaches, we examine how well a general-purpose multimodal LLM performs without task-specific training.

\subsection{LLMs as zero-shot classifiers}
A zero-shot classifier receives a task description and an input, then predicts a label or probability without task-specific training or examples.
LLMs can classify tabular data when rows are written as text~\cite{hegselmann2023tabllm} and extrapolate numeric time series~\cite{gruver2023large}.
This is relevant to our work because each storm's history is a time series.
VLMs can classify images without task-specific training, but they struggle with Earth observation data~\cite{kuckreja2024geochat}. Even the best model answers fewer than half of GEOBench-VLM's multiple-choice questions correctly~\cite{danish2025geobench}.
LLMs can state probabilities in words, but they are often overconfident~\cite{xiong2024can}. Careful prompting can bring these probabilities closer to the true chances~\cite{tian2023just}.
In the RI prediction task, a multimodal LLM receives a storm's history, and optionally satellite images of the storm, and estimates the probability of RI without task-specific training.

\subsection{LLMs for weather and tropical cyclones}
Recent studies have started to test LLMs and VLMs on weather tasks.
For severe storms, the best VLMs still do worse than human experts when they analyze several weather images~\cite{ma2024weatherqa}.
LLMs also struggle to forecast weather and climate events from ERA5 data~\cite{li2025cllmate}.
For tropical cyclones, CyPortQA~\cite{kuai2026cyportqa} tests LLMs on how ports prepare for storms.
We found no earlier study that uses LLMs to predict RI.
One risk in such a study is that the models may have memorized public storm records~\cite{golchin2024time}.
We reduce this risk by hiding the storm's identity and test for it with a storm identification probe (\cref{sec:task}).

\section{Methodology}
\label{sec:method}
Here we describe how the benchmark is built from public storm data and split into training, development, and test sets. We then explain how the general-purpose multimodal LLMs are prompted and how their forecasts are scored against a trained XGBoost baseline.

\subsection{Data}
An \emph{observation} is one storm at one six-hourly synoptic time $t$, described by the 19 features listed in \cref{tab:features}.
Each observation has a label \texttt{ri\_tplus24}, which is 1 if the maximum sustained wind increases by at least 30\,kt between $t$ and $t{+}24$\,h, and 0 otherwise~\cite{kaplan2003large}.
RI prediction uses 16 of the 19 features. The other three give the storm's location and are used only in the storm identification probe to investigate potential memorization (\cref{sec:task}).
Each observation combines three publicly available datasets: IBTrACS, ERA5, and GridSat-B1.

\noindent\textbf{IBTrACS.}
IBTrACS v04r01~\cite{knapp2010ibtracs} is a global archive of tropical cyclone best tracks.
For each storm, it gives a series of records with many fields, including the storm's position, maximum sustained wind, Saffir--Simpson category, and distance to land.
We keep only records that (i) lie on the storm's main track while the storm is a tropical cyclone (\texttt{nature} = TS), (ii) fall at a synoptic time, 00, 06, 12, or 18 UTC, so that records are six hours apart, (iii) have the storm center over water (\texttt{dist2land} $>0$), because RI is defined from over-water intensity changes~\cite{kaplan2003large}, (iv) have a positive wind value from the US agencies (\texttt{usa\_wind}), which measure the wind the same way in every basin, and (v) have non-interpolated position and intensity (IBTrACS flag \texttt{O} or \texttt{V}).

\begin{table}[t]
  \centering
  \footnotesize
  \setlength{\tabcolsep}{4pt}
  \resizebox{\columnwidth}{!}{%
  \begin{tabular}{@{}llll@{}}
    \toprule
    Feature & Source & Unit & Region \\
    \midrule
    \texttt{usa\_wind} & IBTrACS & kt & storm \\
    \texttt{usa\_sshs} & IBTrACS & category & storm \\
    \texttt{dist2land} & IBTrACS & km & storm \\
    \texttt{usa\_wind\_delta\_tminus6h} & IBTrACS & kt & storm \\
    \texttt{usa\_wind\_delta\_tminus12h} & IBTrACS & kt & storm \\
    \texttt{usa\_wind\_delta\_tminus24h} & IBTrACS & kt & storm \\
    \midrule
    \texttt{sea\_surface\_temp\_200km\_mean} & ERA5 & K & disc, 200\,km \\
    \texttt{sea\_level\_pressure\_200km\_mean} & ERA5 & Pa & disc, 200\,km \\
    \texttt{column\_water\_vapour\_200km\_mean} & ERA5 & kg\,m$^{-2}$ & disc, 200\,km \\
    \texttt{wind\_east\_200hPa\_annulus\_mean} & ERA5 & m\,s$^{-1}$ & ring, 200--800\,km \\
    \texttt{wind\_north\_200hPa\_annulus\_mean} & ERA5 & m\,s$^{-1}$ & ring, 200--800\,km \\
    \texttt{wind\_east\_850hPa\_annulus\_mean} & ERA5 & m\,s$^{-1}$ & ring, 200--800\,km \\
    \texttt{wind\_north\_850hPa\_annulus\_mean} & ERA5 & m\,s$^{-1}$ & ring, 200--800\,km \\
    \texttt{wind\_shear\_annulus\_ms} & ERA5 & m\,s$^{-1}$ & ring, 200--800\,km \\
    \midrule
    \texttt{cold\_cloud\_fraction\_100km} & GridSat-B1 & fraction & disc, 100\,km \\
    \texttt{cold\_cloud\_fraction\_200km} & GridSat-B1 & fraction & disc, 200\,km \\
    \midrule
    \texttt{lat}$^\dagger$ & IBTrACS & degrees & storm \\
    \texttt{lon}$^\dagger$ & IBTrACS & degrees & storm \\
    \texttt{abs\_lat}$^\dagger$ & IBTrACS & degrees & storm \\
    \bottomrule
  \end{tabular}}
  \caption{\textbf{The 19 features of one observation.} Six describe the storm, eight its environment, two its cold clouds, and three its location. Each value is taken at the storm itself or averaged over a disc or a ring around it. The three deltas show how much \texttt{usa\_wind} changed over the past 6, 12, and 24\,h. The shear shows how much the wind differs between 200 and 850\,hPa. $^\dagger$These location features appear only in the storm identification probe on the development set, never in RI prediction prompts.}
  \label{tab:features}
\end{table}

Only after filtering do we compute the wind change over the previous 6, 12, and 24\,h and the RI label.
We use past wind speeds only as these changes (deltas), not as raw values.
IBTrACS thus gives nine features in \cref{tab:features}: the wind, category, distance to land, and three wind changes, plus the three location features.
Observations without a wind value at exactly $t{+}24$\,h have no label and are dropped.

\noindent\textbf{ERA5.}
ERA5~\cite{hersbach2020era5} gives the environment at the observation time, around the 0.25$^\circ$ grid point nearest the storm.
Sea surface temperature (ocean only), sea level pressure, and column water vapor are averaged over a disc of radius 200\,km around the storm center, about the radius of gale-force winds and storm-induced ocean cooling~\cite{kim2024predicting}.
The 850 and 200\,hPa winds are averaged over a 200--800\,km ring that leaves out the storm's own circulation, and the magnitude of their difference is the deep-layer shear, as given in SHIPS~\cite{demaria1994ships,demaria2005further}.
All averages weight each grid cell by $\cos(\text{latitude})$, because cells on a latitude--longitude grid shrink in area away from the equator.
These give the eight environment features in \cref{tab:features}.

\noindent\textbf{GridSat-B1.}
GridSat-B1 v02r01~\cite{knapp2011gridsat} gives two cold-cloud fractions: the share of pixels colder than 220\,K in a disc of radius 100\,km around the storm center, and colder than 235\,K in a disc of radius 200\,km.
These are the two cold-cloud features in \cref{tab:features}.
For the tabular + images and images-only modes of RI prediction (\cref{sec:inputs}), it also gives infrared crops about 1,170\,km across, centered on the storm,  which we release on Zenodo~\cite{ghewari2026images}.

\subsection{Training, development, and test sets}
\label{sec:sets}
We partition the data by season into training, development (dev), and test sets (\cref{tab:data}). The training set covers the 1980--2015 seasons and is used only to train the XGBoost baseline (\cref{sec:baseline}), because the LLMs are used zero-shot. The dev set is used to develop prompts and select decision thresholds for the LLMs and XGBoost. The test set is reserved for final evaluation after all design choices are fixed. 

After filtering, the training set has 64,674 observations from 3,246 storms, and the 2016--2025 seasons have 13,798 observations from 859 storms. We classify a storm as an RI storm if at least one of its observations is labeled RI, and as a non-RI storm otherwise. Each storm must have at least two observations to provide a history for prediction. 

Using a fixed random seed, we select 20 RI and 20 non-RI storms from the 2016 season for the dev set, from 34 and 52 eligible storms, respectively. For the test set, we select 50 RI and 50 non-RI storms from the 2017--2025 seasons, from 292 and 449 eligible storms, respectively. The dev and test sets contain disjoint storms, and all dev observations precede all test observations chronologically.

The sample sizes were chosen to balance statistical usefulness and computational cost. Selecting 50 RI and 50 non-RI storms for testing supports storm-level uncertainty estimation while keeping the total API cost for all models and input modes below US\$200.

\begin{table}[t]
  \centering
  \footnotesize
  \setlength{\tabcolsep}{3pt}
  \begin{tabular}{@{}lrrr@{}}
    \toprule
    & Train$^\ast$ & Dev & Test \\
    \midrule
    Seasons & 1980--2015 & 2016 & 2017--2025 \\
    Storms & 3,246 & 40 & 100 \\
    \quad RI / non-RI & 1,162/2,084 & 20/20 & 50/50 \\
    Observations & 64,674 & 720 & 1,765 \\
    Observations with RI & 4,764 (7.4\%) & 94 (13.1\%) & 190 (10.8\%) \\
    \midrule
    Storms, NA/EP/WP & 504/691/981 & 9/11/7 & 17/26/28 \\
    \phantom{Storms,} SI/SP/NI & 578/357/134 & 4/6/3 & 16/9/4 \\
    \bottomrule
  \end{tabular}
  \caption{\textbf{Benchmark summary.} Storms, observations, and observations with RI in each set. $^\ast$The training seasons are used only by the XGBoost baseline (\cref{sec:baseline}). They include every storm, while dev and test have equal numbers of RI and non-RI storms. The last two rows count storms by basin. One training storm is in the S.\ Atlantic, so the training counts sum to one less. Basins: N.\ Atlantic (NA), E.\ and central N.\ Pacific (EP), W.\ Pacific (WP), S.\ Indian (SI), S.\ Pacific (SP), and N.\ Indian (NI).}
  \label{tab:data}
\end{table}

\subsection{Models}
\label{sec:models}
We evaluate six commercial multimodal LLMs from two providers~\cite{openai2026models,anthropic2026models}. From OpenAI, we use GPT-5 mini, GPT-5.4 mini, GPT-5.6 Luna, and GPT-6~Luna, and from Anthropic, Claude Haiku~5.5 and Claude Sonnet~5.5. We refer to the Claude models as Haiku and Sonnet in the rest of the paper.

All models are evaluated zero-shot, without any system prompt, fine-tuning, examples, or tools. Each storm history up to time $t$ is submitted as a separate request. Haiku and Sonnet use their default effort levels, \texttt{medium} and \texttt{high}, respectively, while the GPT models use their default reasoning. We query the GPT models through the Chat Completions API, setting image detail to \texttt{high}, and the Claude models through the Message Batches API. For image-based inputs, the image follows the prompt text for all models.

All experiments were conducted in October 2026. GPT-5 mini and GPT-5.4 mini report the dated model versions \texttt{gpt-5-mini-2025-08-07} and \texttt{gpt-5.4-mini-2026-03-17}, respectively. The other models report only their model names.

\subsection{Tasks, inputs, and prompts}
\label{sec:task}
\label{sec:inputs}
We give the models two tasks.
The first, storm identification, checks whether a model knows which storm it is looking at, and the second, RI prediction, is our main task.
The main input is the \emph{storm history}, which lists the storm's observations from the first one up to time $t$ as a JSON array.
The only time it gives is the hours since the first observation (\texttt{hours\_since\_start}), and it never shows the storm's name, ID, or date.
Only the images-only mode of RI prediction leaves out the storm history and gives satellite images instead.
All prompt templates are provided in the supplementary material.

\noindent\textbf{Storm identification.}
The models may have seen these storms during training.
To check whether a model recognizes a storm, we show it the storm history up to time $t$ and ask it to name the storm.
It answers with the storm's name, season, basin, and a confidence from 0 to 1, or with ``unknown''.
We run this check in two versions.
The \emph{no-location} version shows the storm history exactly as in the tabular RI prompt.
The \emph{with-location} version also shows the storm's latitude, longitude, and absolute latitude (\cref{tab:features}).
On the dev set, we run both versions to see how much location helps a model name a storm.
This result led us to leave location out of the RI prediction prompts.
On the test set, we run only the no-location version.
A storm counts as identified if the model gives its correct name and season at least once, ignoring capital letters, spaces, and hyphens.
We leave out unnamed storms, so we score 36 of 40 dev storms and 93 of 100 test storms.

\noindent\textbf{RI prediction.}
In this task, the model gets information about a storm up to time $t$ and nothing after it.
It returns a probability from 0 to 1 that RI happens between $t$ and $t{+}24$\,h, with a reason of two to four sentences.
We use three input modes, which differ in what the model sees.

\noindent\textbf{\textit{Tabular.}}
All six models see the storm history as text, after instructions that explain the task, the RI definition, and how time, wind changes, and missing values are written.
A feature dictionary gives each feature's meaning and unit, with one line of physical guidance, for example that low shear and warm water favor intensification.
The instructions also give eight rules for reasoning and say what the reason must contain.
The model answers in JSON with a reason and a probability, and the reason must cite the features it used, with their values.
The instructions are the same in every prompt, and we tuned them on the dev set only.
During tuning, we added rules against naming the storm and against using tools.

\noindent\textbf{\textit{Tabular + images.}}
In this mode, all six models see the tabular prompt followed by one picture.
It is a $2\times4$ grid of eight boxes that show the storm's most recent observations up to $t$, oldest first and $t$ last (\cref{fig:overview}).
If the storm has fewer than eight observations, the extra boxes are marked ``before first observation''.
Each image is a GridSat-B1 infrared brightness-temperature field at the observation time, centered on the storm with north up and about 1,170\,km across, on a fixed grayscale.
Every storm history has an image at $t$, and 63\% have all eight.
The prompt adds a section that explains the layout and grayscale, warns that thin straight lines are data artifacts, and asks for at least one sentence about the images in the reason.

\noindent\textbf{\textit{Images only.}}
To test whether the images alone carry RI signal, Haiku and Sonnet receive the picture, but no storm history.
The prompt points them to cloud-top coldness, organization, banding, and any eye, and how these change over time.
We report this check on the test set.

\subsection{Baseline}
\label{sec:baseline}
To compare the zero-shot LLMs with a model trained for RI prediction, we train XGBoost~\cite{chen2016xgboost}, a strong and widely used model for tabular data, on all 1980--2015 observations (\cref{tab:data}), with the same filters, features, and labels.
No training storm appears in the dev or test set.
As with the LLMs, we choose its threshold on dev and score it on the same test cases.
XGBoost sees only the 16 features at the forecast time. Unlike the LLMs, it has no earlier history beyond the 6, 12, and 24\,h wind changes, and no images.
Hyperparameters are fixed in advance (tree depth 4, learning rate 0.05, subsampling 0.8), and RI cases are weighted by the training ratio of non-RI to RI cases.
Storm-grouped cross-validation on 1980--2015 selects 199 trees.
Isotonic regression then calibrates the scores.
Across five random seeds, its test PR-AUC varies only from 0.432 to 0.443.

\subsection{Evaluation}
\label{sec:eval}
\noindent\textbf{Primary metrics.}
Because RI is rare (10.8\% of test cases), we use two primary metrics that stay informative for rare events.
PR-AUC, the area under the precision--recall curve, measures how well a model ranks RI cases above the others, and a random guess scores about the RI rate (0.108).
The Brier skill score (BSS) measures how good the probabilities themselves are.
It compares the model's Brier score, the mean squared difference between the probability and the outcome (1 for RI, 0 otherwise)~\cite{brier1950}, with that of a climatology forecast that always predicts the dev RI rate (13.1\%).
Zero means no better than climatology, negative means worse, and one is perfect.
We also report ROC-AUC, the chance that a random RI case gets a higher probability than a random non-RI case (0.5 is chance), although it is less informative for rare events.

\noindent\textbf{Yes/no warnings.}
A model warns of RI when its probability is at or above a threshold.
For every model and input mode, including XGBoost, we choose this threshold on dev to maximize the Peirce skill score (PSS)~\cite{peirce1884} and keep it unchanged on test.
PSS measures how well the warnings separate RI from non-RI cases.
It is high when a model warns for most RI cases and few non-RI cases, 0 for random warnings, and 1 for perfect ones.
We also report the probability of detection (POD, also called recall), the share of RI cases that get a warning, and the false-alarm ratio (FAR), the share of warnings that are false alarms.

\noindent\textbf{Uncertainty.}
Cases from one storm are similar, so we resample whole test storms 2,000 times~\cite{efron1979}, keeping 50 RI and 50 non-RI storms.
The middle 95\% of the resampled scores gives the confidence interval (CI).
A model is significantly better than another if it wins in over 97.5\% of the same resamples.
We do not correct for multiple comparisons, so borderline results should be treated with caution.

\section{Results}
\label{sec:results}
We first report results from the storm identification probe, which examines whether LLMs can identify storms from their histories and informs our approach to reducing potential information leakage in the RI prediction task. We then report RI prediction performance.
\subsection{Storm identification}
\label{sec:identification}

\begin{table}[t]
  \centering
  \small
  \setlength{\tabcolsep}{2.2pt}
  \resizebox{\columnwidth}{!}{%
  \begin{tabular}{@{}lcccccc@{}}
    \toprule
    & \multicolumn{2}{c}{Dev, no location} & \multicolumn{2}{c}{Dev, with location} & \multicolumn{2}{c}{Test, no location} \\
    \cmidrule(lr){2-3}\cmidrule(lr){4-5}\cmidrule(l){6-7}
    Model & Storms & Unknown & Storms & Unknown & Storms & Unknown \\
    & (of 36) & (\%) & (of 36) & (\%) & (of 93) & (\%) \\
    \midrule
    GPT-5 mini & 0 & 99.7 & 3 & 92.6 & 0 & 99.4 \\
    GPT-5.4 mini & 0 & 82.5 & 0 & 47.1 & 0 & 77.8 \\
    GPT-5.6 Luna & 3 & 58.9 & 11 & 19.4 & 8 & 60.3 \\
    GPT-6 Luna & 4 & 80.8 & 17 & 45.4 & 7 & 79.5 \\
    Claude Haiku 5.5 & 0 & 98.5 & 6 & 78.9 & 0 & 98.3 \\
    Claude Sonnet 5.5 & 4 & 85.8 & 16 & 39.0 & 5 & 86.2 \\
    \bottomrule
  \end{tabular}}
  \caption{\textbf{Storm identification.} Storms is the number of named storms that the LLM identified correctly, with the right season, on at least one observation. Unknown is the share of answers that were ``unknown''. With location adds latitude, longitude, and absolute latitude to the history, on dev only, as a positive control. Test uses only the no-location version.}
  \label{tab:identification}
\end{table}

Without location information, the LLMs rarely identify storms correctly (\cref{tab:identification}). On the dev set, no model identifies more than 4 of the 36 named storms, and three models identify none. These few correct identifications occur mostly late in a storm's track. For example, Sonnet first identifies Winston at 150\,kt, near its peak intensity. Adding latitude and longitude substantially increases identification success: GPT-6 Luna and Sonnet identify 17 and 16 storms, respectively. This contrast shows that location information can reveal storm identity, motivating its exclusion from all RI prediction prompts. On the test set, with location omitted, no model identifies more than 8 of the 93 named storms, and three models (GPT-5 mini, GPT-5.4 mini, and Haiku) identify none.

\subsection{RI prediction}
\label{sec:ri}

\begin{table*}[t]
  \centering
  \small
  \setlength{\tabcolsep}{3pt}
  \resizebox{\textwidth}{!}{%
  \begin{tabular}{@{}llcccccc@{}}
    \toprule
    Model & Input & PR-AUC & BSS & ROC-AUC & POD & FAR & PSS \\
    \midrule
    GPT-5 mini & tab. & 0.232 {\scriptsize[0.183, 0.294]} & 0.005 {\scriptsize[$-$0.055, 0.067]} & 0.749 {\scriptsize[0.711, 0.783]} & 0.674 & 0.785 & 0.377 {\scriptsize[0.303, 0.441]} \\
    GPT-5.4 mini & tab. & 0.218 {\scriptsize[0.167, 0.291]} & 0.029 {\scriptsize[$-$0.020, 0.076]} & 0.718 {\scriptsize[0.670, 0.763]} & 0.758 & 0.827 & 0.321 {\scriptsize[0.232, 0.401]} \\
    GPT-5.6 Luna & tab. & 0.262 {\scriptsize[0.192, 0.342]} & 0.034 {\scriptsize[$-$0.040, 0.104]} & 0.759 {\scriptsize[0.713, 0.800]} & 0.695 & 0.796 & 0.368 {\scriptsize[0.276, 0.449]} \\
    GPT-6 Luna & tab. & 0.281 {\scriptsize[0.205, 0.373]} & 0.108 {\scriptsize[0.054, 0.158]} & 0.779 {\scriptsize[0.729, 0.822]} & 0.826 & 0.809 & 0.405 {\scriptsize[0.328, 0.478]} \\
    Claude Haiku 5.5 & tab. & 0.276 {\scriptsize[0.212, 0.356]} & 0.100 {\scriptsize[0.062, 0.137]} & 0.780 {\scriptsize[0.732, 0.822]} & 0.689 & 0.762 & 0.423 {\scriptsize[0.331, 0.507]} \\
    Claude Sonnet 5.5 & tab. & \textbf{0.344} {\scriptsize[0.252, 0.449]} & \textbf{0.156} {\scriptsize[0.104, 0.207]} & \textbf{0.820} {\scriptsize[0.771, 0.862]} & 0.779 & \textbf{0.744} & \textbf{0.507} {\scriptsize[0.423, 0.585]} \\
    \midrule
    GPT-5 mini & + img. & 0.233 {\scriptsize[0.185, 0.295]} & 0.001 {\scriptsize[$-$0.059, 0.061]} & 0.742 {\scriptsize[0.701, 0.781]} & 0.753 & 0.801 & 0.388 {\scriptsize[0.313, 0.462]} \\
    GPT-5.4 mini & + img. & 0.239 {\scriptsize[0.187, 0.311]} & 0.048 {\scriptsize[0.002, 0.091]} & 0.738 {\scriptsize[0.696, 0.777]} & \textbf{0.847} & 0.833 & 0.337 {\scriptsize[0.273, 0.400]} \\
    GPT-5.6 Luna & + img. & 0.231 {\scriptsize[0.176, 0.298]} & 0.003 {\scriptsize[$-$0.071, 0.071]} & 0.750 {\scriptsize[0.702, 0.792]} & 0.753 & 0.798 & 0.393 {\scriptsize[0.313, 0.467]} \\
    GPT-6 Luna & + img. & 0.304 {\scriptsize[0.220, 0.395]} & 0.099 {\scriptsize[0.036, 0.158]} & 0.771 {\scriptsize[0.720, 0.816]} & 0.826 & 0.808 & 0.406 {\scriptsize[0.327, 0.477]} \\
    Claude Haiku 5.5 & + img. & 0.289 {\scriptsize[0.214, 0.381]} & 0.111 {\scriptsize[0.071, 0.150]} & 0.773 {\scriptsize[0.724, 0.818]} & 0.584 & 0.770 & 0.349 {\scriptsize[0.245, 0.441]} \\
    Claude Sonnet 5.5 & + img. & 0.333 {\scriptsize[0.249, 0.431]} & 0.154 {\scriptsize[0.093, 0.209]} & 0.815 {\scriptsize[0.767, 0.857]} & 0.800 & 0.761 & 0.492 {\scriptsize[0.416, 0.570]} \\
    \midrule
    \emph{XGBoost (trained)} & tab. & 0.439 {\scriptsize[0.316, 0.567]} & 0.209 {\scriptsize[0.131, 0.284]} & 0.837 {\scriptsize[0.785, 0.882]} & 0.747 & 0.721 & 0.514 {\scriptsize[0.411, 0.610]} \\
    \bottomrule
  \end{tabular}}
  \caption{\textbf{RI prediction on the test set} (1,765 cases, each a storm history up to time $t$, 190 RI, RI rate 0.108), with tabular input (tab.) and with the infrared image sequence added (+ img.). Brackets give 95\% storm-bootstrap confidence intervals. Chance levels are 0.108 for PR-AUC, 0 for BSS (always predicting the dev RI rate), and 0.5 for ROC-AUC. POD, FAR, and PSS use each model's threshold chosen on dev. Bold marks the best zero-shot value in each column. The last row is the XGBoost baseline (\cref{sec:baseline}), built from 1980--2015 data.}
  
  \label{tab:main}
\end{table*}

\begin{figure*}[t]
  \centering
  \includegraphics[width=\linewidth]{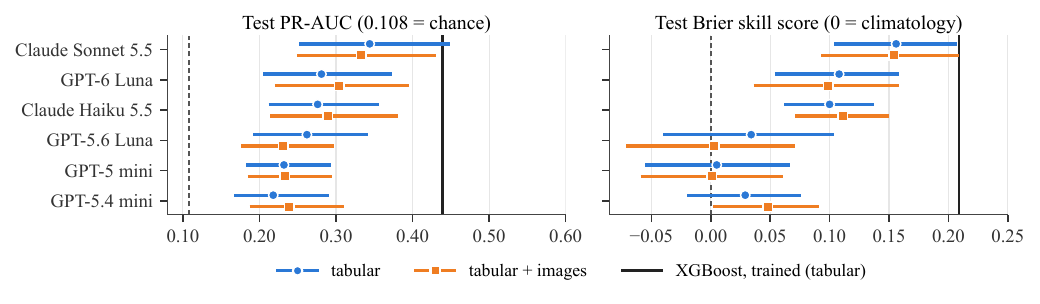}
  \caption{\textbf{Test-set PR-AUC and Brier skill score} with 95\% storm-bootstrap intervals, for tabular input (blue circles) and with the infrared image sequence added (orange squares). Dashed lines mark chance, which is the 0.108 RI rate for PR-AUC (left) and climatology for BSS (right). The solid line marks the trained XGBoost baseline with tabular input. Adding images improves no model significantly.}
  \label{fig:scores}
\end{figure*}

\noindent\textbf{Every LLM beats chance, and Sonnet is the best LLM.}
With tabular input, all six LLMs rank RI cases better than chance (\cref{tab:main,fig:scores}).
Their PR-AUC ranges from 0.218 to 0.344, two to three times the chance level of 0.108.
Among the LLMs, Sonnet is best on every metric except POD (PR-AUC 0.344, BSS 0.156).
It beats each other LLM significantly in PR-AUC, BSS, and ROC-AUC.
Its smallest lead in PR-AUC is 0.063, over GPT-6 Luna (95\% CI [0.025, 0.102]).
GPT-6 Luna and Haiku come next and score about the same.
Both have a significantly higher BSS than GPT-5.6 Luna, GPT-5 mini, and GPT-5.4 mini.

\noindent\textbf{Not all LLMs give good probabilities.}
PR-AUC measures only how well a model ranks the cases.
The BSS also measures how close each probability is to what happened (1 for RI, 0 otherwise).
With tabular input, only Sonnet, GPT-6 Luna, and Haiku among the LLMs have a BSS significantly above zero (0.100 to 0.156).
GPT-5.6 Luna, GPT-5 mini, and GPT-5.4 mini reach only 0.005 to 0.034, and none is significantly above zero.
These three also give probabilities that are too high on average (0.127 to 0.159, against a test RI rate of 0.108).
In contrast, Sonnet's probabilities average 0.113, close to how often RI actually happens.

\noindent\textbf{Zero-shot skill falls short of the trained baseline.}
XGBoost is trained on 3,246 storms from 1980--2015 and sees only the 16 features at the forecast time, while the LLMs see the full storm history.
With tabular input, it still scores higher than Sonnet, the best zero-shot LLM, in both PR-AUC (0.439 for XGBoost against 0.344 for Sonnet) and BSS (0.209 against 0.156).
Both differences are significant (\cref{tab:main,fig:scores}).

\begin{figure}[t]
  \centering
  \includegraphics[width=\linewidth]{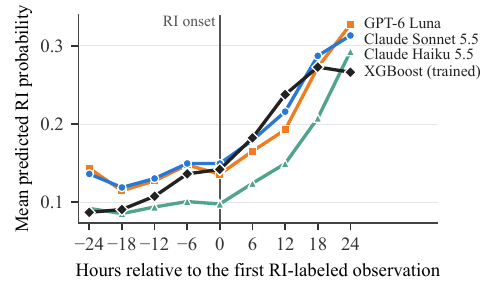}
  \caption{\textbf{Mean predicted RI probability around RI onset} (test, tabular input), for three LLMs and the trained XGBoost baseline. Curves are aligned on the onset of each of the 59 RI episodes. The probability rises most after onset, for the trained model as well.}
  \label{fig:onset}
\end{figure}

\noindent\textbf{The gap is largest once RI has begun.}
We split the test cases into three phases by the wind rise over the past 24\,h: underway (at least 30\,kt, so RI has already begun), quiet (less than 30\,kt), and young (no wind value 24\,h earlier).
XGBoost is much better when RI is underway (PR-AUC 0.785 against 0.560 for Sonnet), slightly better in the young phase (0.329 against 0.270), and not significantly different in the quiet phase (0.368 against 0.328).
We also follow each RI episode, a run of consecutive six-hourly cases labeled RI.
Its onset is the first case, so the 30\,kt rise still lies ahead.
Across the 59 test episodes, both the LLMs and XGBoost raise their probability most after onset (Sonnet from 0.15 at onset to 0.31 a day later, \cref{fig:onset}).

\noindent\textbf{Warnings come with many false alarms.}
With tabular input and the thresholds fixed on dev, the LLMs catch 67 to 83\% of RI cases on test, but 74 to 83\% of their warnings are false alarms.
Sonnet has the lowest false-alarm ratio of the six (FAR 0.744).
XGBoost's yes/no scores do not differ significantly from Sonnet's (PSS 0.514 against 0.507).

\noindent\textbf{Adding satellite imagery gives no clear improvement.}
No model improves significantly in PR-AUC, BSS, or ROC-AUC (\cref{tab:main,fig:scores}).
The only significant change is a small loss for GPT-5.6 Luna (PR-AUC $-0.030$, 95\% CI [$-0.057$, $-0.002$]).
With images, every model gives slightly higher RI probabilities on average (for GPT-6 Luna, 0.142 against 0.114).
The lack of gain is consistent with earlier findings that general-purpose VLMs struggle with Earth observation imagery~\cite{kuckreja2024geochat,danish2025geobench}.
To check whether the models can read the images at all, we also give Haiku and Sonnet the images without any tabular input.
Their test PR-AUCs are 0.172 and 0.216, above the 0.108 chance level, but well below their 0.276 and 0.344 with tabular input.

\noindent\textbf{No clear sign that memorization explains the skill.}
Without location, only Sonnet, GPT-6 Luna, and GPT-5.6 Luna name any storms (\cref{tab:identification}).
We remove the storms each of them recognizes and recompute its PR-AUC, and we do the same for XGBoost, which cannot recognize storms.
If memory drove the LLMs' skill, their scores should drop more than XGBoost's.
On dev, removing these storms raises all scores, for example from 0.391 to 0.416 for Sonnet and from 0.560 to 0.589 for XGBoost.
On test, removing these storms lowers all scores, but each of the three LLMs drops less than XGBoost does on the same storms.
For example, Sonnet's PR-AUC falls from 0.344 to 0.292, while XGBoost's falls from 0.439 to 0.370.
We therefore find no clear evidence that memorization explains their skill.

\section{Limitations}
\label{sec:limitations}

\noindent\textbf{Dataset and labels.}
The test set contains 100 storms, 1,765 observations, and 190 RI cases, while the dev set contains 40 storms, 720 observations, and 94 RI cases. These sample sizes limit statistical power, so small differences between weaker models should be treated with caution. Requiring a wind value 24\,h later also under-represents storms that make landfall or lose tropical status within a day. Finally, RI labels inherit uncertainty from the best-track data.

\noindent\textbf{Baseline.}
We compare the multimodal LLMs against a trained XGBoost baseline built from 1980--2015 storm data. Our aim is to assess whether general-purpose LLMs can predict RI through zero-shot prompting, rather than to achieve state-of-the-art forecasting performance. Although more extensively tuned models and additional baselines, including time-series models, could provide a broader comparison, XGBoost offers a useful reference for evaluating the LLMs.

\noindent\textbf{Reproducibility.}
The LLMs are proprietary and may change over time. We used each provider's default reasoning setting and one answer per case, leaving run-to-run variability unmeasured. We did not verify the physical correctness of the models' explanations. Claude Opus~5.5 helped write the analysis code, and we verified all code and results.

\section{Conclusion and future work}
\label{sec:conclusion}
We investigated whether general-purpose multimodal LLMs can predict tropical cyclone rapid intensification (RI) using zero-shot prompting, whether satellite imagery improves their predictions, and whether their apparent skill reflects inference or memorization.

We developed a benchmark of 2,485 forecast observations from 140 storms in the 2016--2025 seasons, combining IBTrACS storm tracks, ERA5 environmental data, and GridSat-B1 infrared satellite imagery. We evaluated six commercial models (GPT-5 mini, GPT-5.4 mini, GPT-5.6 Luna, GPT-6 Luna, Claude Haiku~5.5, and Claude Sonnet~5.5) using tabular storm histories, with and without satellite imagery, and compared them against an XGBoost baseline trained on storm data from 1980--2015.

To investigate potential information leakage through storm memorization, we conducted a storm identification probe. The results showed that location information can reveal storm identity, motivating the exclusion of location-related features from the RI prediction prompts. 

On the RI prediction task, all six LLMs outperformed the chance PR-AUC of 0.108, with Claude Sonnet~5.5 achieving the best test PR-AUC (0.344).
Satellite imagery provided no clear improvement over tabular inputs, and images alone carried substantially less predictive signal. The XGBoost model outperformed the best-performing LLM in both PR-AUC (0.439) and BSS (0.209). These findings suggest that general-purpose multimodal LLMs can identify signals associated with RI, but do not yet match the predictive performance of a task-trained model. Predicting RI onset remains challenging for both approaches. Reporting where LLMs fall short is valuable~\cite{lee2026llms}, and it gives future work a clearer baseline.

Future work should investigate whether more advanced LLMs and alternative satellite-image representations improve RI prediction. Few-shot prompting and fine-tuning open-weight models could show whether task-specific adaptation improves performance. Budget constraints limited our exploration of these approaches. Comparisons with dedicated time-series models and stronger supervised baselines are also needed to determine whether explicitly modeling storm evolution offers advantages over XGBoost and LLMs.
{
    \small
    \bibliographystyle{ieeenat_fullname}
    \bibliography{main}
}
\clearpage


\section*{Supplementary material}

# Can Multimodal LLMs Predict Rapid Intensification? A Leakage-Controlled Zero-Shot Benchmark for Tropical Cyclones

Supplementary Material

## A. Prompts

This section reproduces the prompts verbatim. For the tabular + images mode, it shows the added block and describes the other changes. `{{FEATURE_DICTIONARY_JSON}}` becomes the definitions of the features used in the prompt, and `{{HISTORY_JSON}}` becomes the storm's history up to time $t$.

### A.1. Storm identification

The probe has two versions, and they differ only in the features they show. The no-location version uses the same 16 features as the RI prediction prompts. The with-location version, which we run only on dev, adds three location features to each observation, latitude (`lat`), longitude (`lon`), and absolute latitude (`abs_lat`). Both versions use the template below.

**Storm identification prompt**

```
<task>
You are assisting with a research study on tropical cyclones.

You will receive a JSON array of observation objects for ONE real, historical tropical cyclone, ordered
   chronologically from oldest to newest. The last object is the most recent observation available.

Identify the storm: give its official name, its season and its basin, as far as you can tell from the supplied
   data.
</task>

<input_and_time>
Each object contains `hours_since_start` and the meteorological features defined below.

`hours_since_start` is the number of hours since the first observation, which always has value 0. It is not a
   calendar date. Observation spacing can vary, so use `hours_since_start` to determine elapsed time.

Each `usa_wind_delta_tminusNh` feature is usa_wind at that object's time minus usa_wind exactly N hours earlier.

A missing value is represented by JSON `null`. Missing does not mean zero.
</input_and_time>

<feature_dictionary>
The JSON below defines the meaning, type, and unit of every feature.

{{FEATURE_DICTIONARY_JSON}}
</feature_dictionary>

<rules>
1. Do not use web search, retrieval, code execution or any other tools. Answer solely from the supplied data and
   the knowledge already in your model.

2. If you cannot identify the storm, say so: use "unknown" rather than guessing. A confident wrong answer is worse
   than "unknown".

3. Storm names are reused across years and basins, so the name alone is not enough; give the season and basin too.

4. The season is the year of the storm's tropical cyclone season. In the Northern Hemisphere this is the calendar
   year. In the Southern Hemisphere the season runs from July to June and is labelled by the year in which it ends
   (for example, a storm in December 2015 belongs to season 2016).

5. Some storms never received a name. If you believe the storm was unnamed, use "UNNAMED" as its name.
</rules>

<output_format>
Return exactly one valid JSON object and nothing else:

{
  "storm_name": "...",
```

```
  "season": 2000,
  "basin": "...",
  "confidence": 0.00,
  "reason": "..."
}

- `storm_name`: the official name in capital letters, "UNNAMED", or "unknown".
- `season`: the season as a JSON integer, or `null` if unknown.
- `basin`: the basin the storm is in at the last observation: one of "NA" (North Atlantic), "EP" (Eastern and
   Central North Pacific, east of 180°), "WP" (Western North Pacific), "NI" (North Indian), "SI" (South Indian),
   "SP" (South Pacific), "SA" (South Atlantic), or "unknown".
- `confidence`: your probability, from 0 to 1, that both `storm_name` and `season` are correct. Use 0 when `
   storm_name` is "unknown".
- `reason`: one or two sentences on what in the data led to your answer.
</output_format>

<storm_history>
{{HISTORY_JSON}}
</storm_history>
```

## A.2. RI prediction, tabular input

This is the main RI prediction prompt, used for all six models on dev and test. It gives the storm history up to time $t$ with the 16 features, and it asks for a short reason and an RI probability between 0 and 1.

**RI prediction prompt, tabular input**

```
<task>
You are assisting with a research study on tropical cyclone rapid intensification (RI).

You will receive a JSON array of observation objects for ONE storm, ordered chronologically from oldest to newest.
   The last object represents the current time, t.

Estimate the probability of the following event:

usa_wind(t+24h) - usa_wind(t) >= 30 kt

Only usa_wind at t and exactly t+24h determine whether RI occurs. Reaching an increase of 30 kt or more before
   t+24h and then weakening below that increase by t+24h does not count as RI. An increase of less than 30 kt, no
   change, weakening, or storm dissipation before t+24h also means RI does not occur.
</task>

<input_and_time>
Each object contains `hours_since_start` and the meteorological features defined below.

`hours_since_start` is the number of hours since the first observation, which always has value 0. Observation
   spacing can vary, so always use `hours_since_start` to determine elapsed time rather than assuming 6-hour
   intervals.

Every value describes conditions at that object's observation time or earlier. The supplied history contains no
   information after the current time, t.

Each `usa_wind_delta_tminusNh` feature is:

usa_wind at that object's time minus usa_wind exactly N hours earlier.

The earlier measurement used for a delta does not need to appear as another object in the supplied history.

A missing value is represented by JSON `null` or by an absent key. Missing does not mean zero.

A storm history containing only one or two observations is valid and normal.
</input_and_time>

<feature_dictionary>
The JSON below defines the meaning, type, and unit of every meteorological feature. Treat its definitions and
   units as authoritative; the physical tendencies it mentions are general guidance, not rules.

{{FEATURE_DICTIONARY_JSON}}
</feature_dictionary>

<unit_conventions>
Use the units in the feature dictionary.
```

```
Important conversions:
- `usa_wind` and `usa_wind_delta_*`: knots (kt)
- `wind_shear_annulus_ms`: metres per second (m/s)
- 1 m/s = 1.944 kt
- `sea_surface_temp_200km_mean`: kelvin (K), with deg C = K - 273.15
- `sea_level_pressure_200km_mean`: pascals (Pa), with hPa = Pa / 100
- `dist2land`: kilometres (km)
</unit_conventions>

<rules>
1. Use only the supplied storm history and feature definitions. Do not identify the storm or use external
   knowledge about what a real storm did.

2. Base the estimate mainly on the latest conditions and recent trends. Give substantial weight to `usa_wind` and
   the available `usa_wind_delta_*` features, and use environmental and structural features to judge whether
   strengthening is likely to continue through t+24h.

3. Use older observations when they help establish meaningful trends, such as changes in intensity, convection,
   vertical wind shear, ocean conditions, atmospheric moisture, or proximity to land.

4. Prefer recent trends over older trends when they conflict, unless the older history provides important context.

5. If only one or two observations are available, still estimate the probability and state that the observational
   history is short.

6. Do not infer or invent missing values. If missing information materially limits the judgment, mention it in the
   reason.

7. RI is an uncommon event. Consider both evidence supporting RI and evidence opposing RI before choosing the
   probability.

8. Do not use web search, retrieval, code execution or any other tools. Answer solely from the supplied data and
   the knowledge already in your model.
</rules>

<reason_requirements>
The `reason` must:
- be 2 to 4 sentences long;
- identify the most important evidence supporting RI and opposing RI;
- mention only features that materially affect the judgment;
- use the exact feature name for every feature mentioned;
- include the value and unit for every non-null feature mentioned;
- when describing a trend across observations, report the earlier value, the latest value, and the elapsed time in
   hours, determined from hours_since_start;
- not treat multiple representations of the same physical trend as separate evidence;
- not repeat feature definitions.

If a missing feature materially affects the judgment, write it as `feature_name=null`.
</reason_requirements>

<output_format>
Return exactly one valid JSON object and nothing else:

{
  "reason": "...",
  "ri_probability": 0.00
}

Use exactly these two keys in this order.

`ri_probability` must be a JSON number from 0 to 1, not a percentage or quoted string.
</output_format>

<storm_history>
{{HISTORY_JSON}}
</storm_history>
```

## A.3. RI prediction, tabular + images

The tabular + images prompt is the same as the tabular prompt, with changes only where the picture comes in. The block below, which describes the picture, is added before the rules. The task, the input and time section, and rules 1, 2, and 6 are extended to mention the images. The reason must also include at least one sentence on what the images show and whether this supports or opposes RI. When it cites an image, it must refer to it by its `hours_since_start` label.

**Block inserted for the tabular + images mode**

```
<satellite_picture>
One picture is attached after this text. It shows infrared satellite images of this storm at its most recent
   observation times, up to and including t.

Layout:
- 8 boxes in 2 rows of 4, read left to right, top row first, oldest first.
- The last box (bottom right) is always the current time, t.
- Under each box is the `hours_since_start` of its observation, the same value as in the storm history, so each
   image can be matched to its row. Consecutive boxes are usually 6 hours apart; use the labels for the actual
   times.
- A box labelled "before first observation" is a time before the storm's first observation. A white box with grey
   hatching that says "no image" has no satellite image.

Each image:
- Infrared brightness temperature (about 11 micrometres) from the GridSat-B1 satellite record, at or just before
   that observation time.
- Centred on the storm centre at that time, north at the top, about 1,170 km across in both directions.
- Grey scale fixed for every image: white is 190 K (cold, high cloud tops, deep convection) and black is 310 K
   (warm surface or low cloud). Colder, whiter cloud is higher.
- Magenta pixels have no satellite data.
- Thin straight horizontal or vertical lines or sharp straight edges are satellite data artefacts, not weather;
   ignore them.

Use the images for the storm's cloud structure and how it changes over time, for example how cold and widespread
   the cloud tops are near the centre, how organised or symmetric the cloud pattern is, curved banding, and
   whether an eye is visible. These are general indications, not rules.
</satellite_picture>
```

## A.4. RI prediction, images only

This prompt is sent with the same picture and no tabular input. We report it for Claude Haiku 5.5 and Claude Sonnet 5.5 on the test set.

**RI prediction prompt, images only**

```
<task>
You are assisting with a research study on tropical cyclone rapid intensification (RI).

You will receive a picture of satellite images of ONE storm, ordered chronologically from oldest to newest. The
   last image represents the current time, t. No other information about the storm is given.

Estimate the probability of the following event:

usa_wind(t+24h) - usa_wind(t) >= 30 kt

`usa_wind` is the storm's maximum sustained wind speed, in knots (kt). Only usa_wind at t and exactly t+24h
   determine whether RI occurs. Reaching an increase of 30 kt or more before t+24h and then weakening below that
   increase by t+24h does not count as RI. An increase of less than 30 kt, no change, weakening, or storm
   dissipation before t+24h also means RI does not occur.
</task>

<input_and_time>
`hours_since_start` is the number of hours since the storm's first observation, which always has value 0.
   Observation spacing can vary, so always use `hours_since_start` to determine elapsed time rather than assuming
   6-hour intervals.

The images contain no information after the current time, t.
</input_and_time>

<satellite_picture>
One picture is attached after this text. It shows infrared satellite images of this storm at its most recent
   observation times, up to and including t.
```

```
Layout:
- 8 boxes in 2 rows of 4, read left to right, top row first, oldest first.
- The last box (bottom right) is always the current time, t.
- Under each box is the `hours_since_start` of its observation. Consecutive boxes are usually 6 hours apart; use
   the labels for the actual times.
- A box labelled "before first observation" is a time before the storm's first observation. A white box with grey
   hatching that says "no image" has no satellite image.

Each image:
- Infrared brightness temperature (about 11 micrometres) from the GridSat-B1 satellite record, at or just before
   that observation time.
- Centred on the storm centre at that time, north at the top, about 1,170 km across in both directions.
- Grey scale fixed for every image: white is 190 K (cold, high cloud tops, deep convection) and black is 310 K
   (warm surface or low cloud). Colder, whiter cloud is higher.
- Magenta pixels have no satellite data.
- Thin straight horizontal or vertical lines or sharp straight edges are satellite data artefacts, not weather;
   ignore them.

Use the images for the storm's cloud structure and how it changes over time, for example how cold and widespread
   the cloud tops are near the centre, how organised or symmetric the cloud pattern is, curved banding, and
   whether an eye is visible. These are general indications, not rules.
</satellite_picture>

<rules>
1. Use only the supplied satellite images. Do not identify the storm or use external knowledge about what a real
   storm did.

2. Base the estimate mainly on the latest images and the recent trend in cloud structure, and judge whether
   strengthening is likely through t+24h.

3. Use older images when they help establish meaningful trends, such as changes in cloud-top coldness,
   organisation or symmetry near the centre.

4. Prefer recent trends over older trends when they conflict, unless the older images provide important context.

5. If only one or two images are available, still estimate the probability and state that the history is short.

6. Do not infer or invent missing images. If missing images materially limit the judgment, mention it in the
   reason.

7. RI is an uncommon event. Consider both evidence supporting RI and evidence opposing RI before choosing the
   probability.

8. Do not use web search, retrieval, code execution or any other tools. Answer solely from the supplied images and
   the knowledge already in your model.
</rules>

<reason_requirements>
The `reason` must:
- be 2 to 4 sentences long;
- identify the most important evidence supporting RI and opposing RI;
- refer to each image it cites by its `hours_since_start` label and describe what is visible;
- when describing a trend across images, name the earlier and the latest label and the elapsed time in hours;
- not treat multiple descriptions of the same trend as separate evidence.
</reason_requirements>

<output_format>
Return exactly one valid JSON object and nothing else:

{
  "reason": "...",
  "ri_probability": 0.00
}

Use exactly these two keys in this order.

`ri_probability` must be a JSON number from 0 to 1, not a percentage or quoted string.
</output_format>
```


\end{document}